\documentclass[letterpaper, 10 pt, conference]{ieeeconf}  %

\IEEEoverridecommandlockouts

\usepackage{graphics} %
\usepackage{epsfig} %
\usepackage{amsmath} %
\usepackage{amssymb}  %
\usepackage{graphicx}  %
\usepackage{subfig}    %
\usepackage{subcaption}
\usepackage{censor}

\usepackage{calc}

\newlength{\eulogow}
\title{\LARGE \bf Trajectory and Variable Stiffness Generalization via Passivity-Preserving Dynamic Movement Primitives for Human-Robot Co-manipulation}

\author{Georgios~Kassavetakis$^{2}$,~Paris~Oikonomou$^{1,2}$~and~Costas~S.~Tzafestas$^{2,1}$%
 \thanks{\hspace*{-0.2cm}$^{1}$HERON - Hellenic Robotics Center of Excellence, Athena RC, Athens, Greece.}
 \thanks{\hspace*{-0.2cm}$^{2}$School of Electrical and Computer Engineering, National Technical University of Athens, Athens, Greece. ({\tt\small email: ktzaf@cs.ntua.gr})}
 \thanks{\hspace*{-0.2cm}%
 \parbox[c]{\dimexpr\linewidth-\eulogow-0.6cm\relax}{%
 This project is funded by the European Union under Horizon Europe
(grant No.~101136568 - HERON).}%
 \hspace{0.3cm}%
 \parbox[c]{\eulogow}{\includegraphics[width=\linewidth]{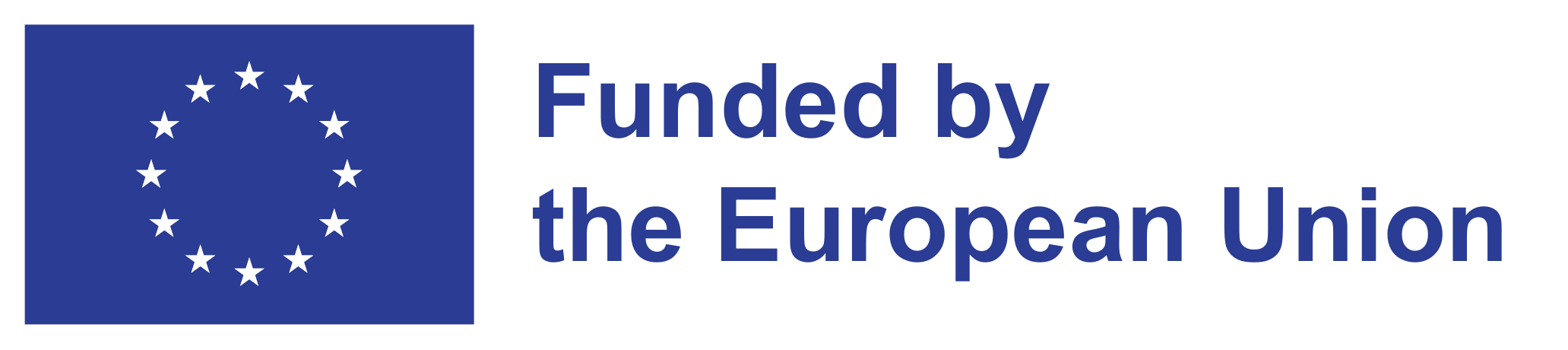}}}%
}

\begin{document}

\maketitle
\thispagestyle{empty}
\pagestyle{empty}

\begin{abstract}

Human-robot collaboration has been a driving factor of Industry 4.0, encouraged by safety-oriented manipulators such as cobots, which operate without protective barriers separating the human and robot workspace. These robots enable new programming paradigms for human operators, with Learning from Demonstration (LfD) being one of the emerging tools.
In this paper, we propose a human-robot co-manipulation framework based on the Dynamic Movement Primitive (DMP) formulation, learning both trajectory and stiffness from kinesthetic demonstrations to build a Movement Primitive library. Encoding stiffness within the DMP allows the reproduction of the demonstrated force-related behavior without requiring direct force measurement during execution. The learned primitives are generalized through a novel task-based coupling term built on potential fields, enabling dynamic collaboration and successful task execution from a single demonstration. Safety during collaboration is ensured by a stiffness derivative--based energy tank passivity mechanism that filters the desired stiffness adaptation.
The framework's performance is evaluated in a real-life scenario where a 7-DoF robotic manipulator and a human perform a collaborative load-carrying task.

\end{abstract}

\section{Introduction}

Human-Robot Collaboration (HRC) usually refers to the synergy of a robotic system -- usually a cobot -- and a human sharing the same workspace and interacting to accomplish collaborative tasks~\cite{CobotSurvey2019}. 
Collaborative manipulation is a widely studied task, where a robot and a human aim to place or move an object through cooperation to accomplish the task with minimal force exerted by the human, exploiting the unique features of each side: the human's perception and the robot's precision. 
Dynamic role-switching characterizes cooperation in these tasks, varying across different directional axes. The interacting agents continuously alternate between leading and following, jointly manipulating the object by allowing the individual with superior instantaneous knowledge to guide the interaction.
To this end, we propose a human-robot co-manipulation framework, utilizing learning from demonstration techniques to obtain task knowledge. 
The trajectory and stiffness learning uses the DMP formulation to create a Movement Primitive (MP) library, allowing the reproduction of force-related behaviors and exploit all the acquired knowledge of the workspace.
The learned primitives are generalized using a novel task-based coupling term based on potential fields, enabling the integration of admittance-like behaviors in motion planning, and the force generalization via stiffness modulation.
Moreover, collaborative tasks require the independent minimization of pose and force metrics, which we address by decomposing the pose components using the demonstrated forces, enabling human-guided generalization while the robot exerts task-based forces.
We also propose a less conservative energy tank-based passivity mechanism, applied to the stiffness DMP, that guarantees theoretically proven safety of the human-robot collaboration.
Overall, the proposed methodology offers the following contributions:
\begin{itemize}
  \item an adaptive task-based pose generalization method;
  \item a variable stiffness-based force generalization method that alleviates the need for direct force measurement during execution;
  \item a force-related task pose decomposition;
  \item a passivity-based stiffness adaptation mechanism enabling safe collaboration.
\end{itemize}

\begin{figure}[t]
    \centering
     \includegraphics[width=0.99\linewidth]{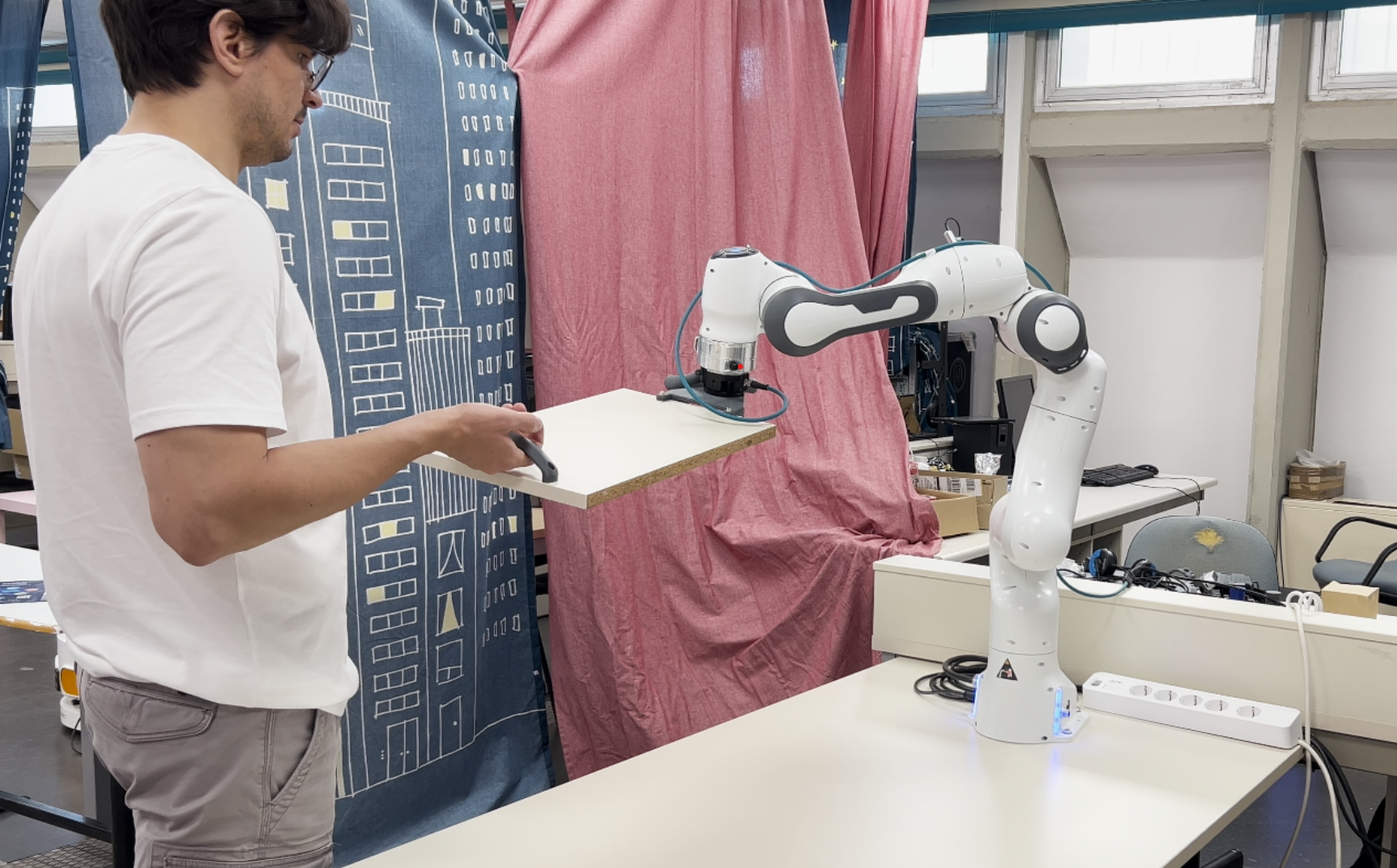}
    \caption{\small{
    A Franka Emika Panda manipulator performs a load-carrying task in collaboration with a human. The robot executes a known trajectory, adjusted in pose and force according to the human operator's deviations.
    }}
    \vspace{-.6cm}
    \label{fig:placeholder}
\end{figure}

\section{Related Work}

\subsection{Stiffness in Trajectory Representation}
The use of the DMP formulation to represent task stiffness has been introduced recently in~\cite{Dou2022},~\cite{Zhang2022}~and~\cite{Yu2022}, each differing in the DMP learning procedure. In~\cite{Dou2022}, stiffness data are retrieved using a tactile sensor, while multiple demonstrations and their segmentation yield the desired trajectory. In~\cite{Zhang2022}, multiple demonstrations train a Gaussian Mixture Model. A single desired trajectory is obtained by Gaussian Mixture Regression to train a DMP, while stiffness is derived from the variance of the demonstrations. In~\cite{Yu2022}, stiffness is obtained from Electromyography (EMG) signals from the human tutor's upper limb and used to train a stiffness-encoding DMP. Although these methods enable the encoding of complex tasks, they lack goal-related generalization: while their generalization capabilities are experimentally validated, choosing the right goal to execute the generalized task is not trivial. We propose an adaptive stiffness-based generalization method that minimizes the distance between the robot's end-effector pose and the impedance controller's reference pose, resulting in exerted force generalization.

\subsection{Stiffness Control and Force Reproduction}
Force reproduction using stiffness control laws has been addressed in~\cite{AbuDakka2015}, where an offset of the desired trajectory is iteratively learned from force measurements, enabling accurate reproduction of the demonstrated force profile. We similarly employ the offset mechanism, but rather than adapting the offset weights through a time-consuming trial-and-error learning approach, we integrate the adaptation process directly into the stiffness component of the control law, providing online adjustment.
A combined approach to reproduce the desired force profile with a variable impedance profile is presented in~\cite{Zeng2022}, where DMPs are used to encode trajectory, and RBF neural networks are employed to encode the desired stiffness and force of the reproduced interaction of the robot with the environment. Desired stiffness parameters are obtained via a recursive online learning procedure based on a biomimetic control law, while position and force are obtained from human demonstrations. Online adaptation during the reproduction of the desired task is achieved via a recursive optimization law. We propose a similar optimization-based approach based on the executing task, formulated as a coupling term in the DMP equations, in the safety-critical setting of human-robot collaboration.

\subsection{Primitive Adaptation}
The adaptation of a learned primitive based on sensory feedback, such as force measurements, has been addressed in~\cite{Gams2014}, where the external force is used as a coupling term at both velocity and acceleration level. An alternative formulation has been introduced in~\cite{Kramberger2018}, where the integral of the velocity coupling is used as a new target of the executed DMP. In the proposed adaptation method, we opt for this formulation, since it can be used to describe the effect of a real force on a second order system. However, we further extend it by replacing the measured forces with virtual ones derived from task-specific potential fields.

Coupling-term-based adaptation to achieve task execution has been widely incorporated in the DMP framework. In~\cite{Dong2021}, a stiffness adaptation method is proposed to pick and place objects of unknown weight. However, the stiffness adaptation can violate the passivity condition and the bandwidth limitations~\cite{Kronander2016}. We address these by incorporating an energy tank similar to~\cite{Shahriari2017}, and a bandwidth-limiting coupling term. 
We also ensure continuous exerted force when energy is depleted via a modification in the energy tank which exploits our variable stiffness formulation.
The admittance controller proposed in~\cite{Kramberger2018} pursues a different adaptation objective, implemented at the DMP's trajectory-planning level. 
However, its passivity is ensured only under constant stiffness, whereas our energy tank-based approach guarantees passivity in the presence of variable stiffness.

\subsection{Human Intention Prediction}
A critical part of human-robot collaboration tasks is the prediction of the human's intention. In~\cite{Lai2022}, force measurements and a probabilistic interaction primitive model are used to predict the human's goal. We utilize a similar approach by using the concept of critical points~\cite{Kordia2021} to map the used workspace, learning possible goals and trajectories of the collaborative movement. Our approach does not contain probabilistic reasoning, making it appealing when demonstrations are limited.

\begin{figure*}[t]
    \centering
\includegraphics[width=.90\linewidth]{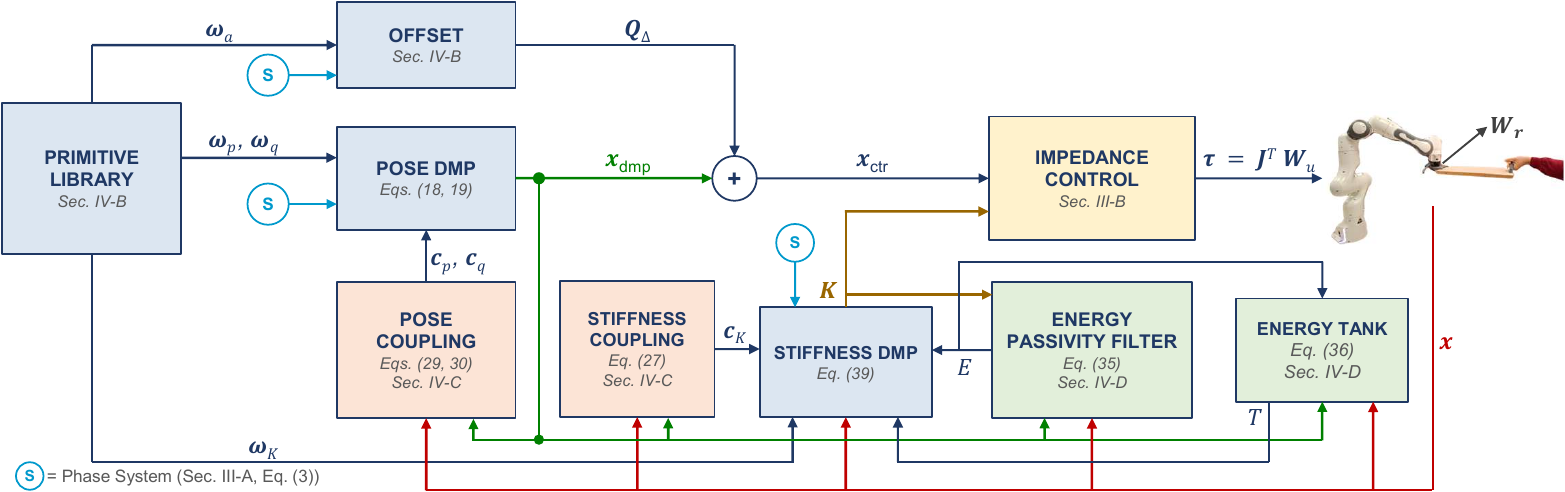}
\vspace{-0.2cm}
\caption{\small{
Proposed control architecture. Phase-synchronized DMP primitives and offset term $\boldsymbol{Q}_\mathrm{\Delta}$, parameterized by the learned weights of the primitive library, generate the commanded pose $\boldsymbol{x}_\mathrm{ctr}$ that the Cartesian impedance controller tracks via $\boldsymbol{\tau} = \boldsymbol{J}^{\top}\boldsymbol{W}_u$. Pose and stiffness coupling terms adapt the primitives online from the measured state $\boldsymbol{x}$ and the reference $\boldsymbol{x}_\mathrm{dmp}$, while an energy tank with state $T$ and a passivity filter regulate the variable stiffness $\boldsymbol{K}$ to preserve passivity of the interaction under the exerted wrench $\boldsymbol{W}_r$. Block annotations reference the defining sections and equations.
}}
\vspace{-0.6cm}
\label{fig:block_diagram}
\end{figure*}

\section{Preliminaries}

The Dynamic Movement Primitives (DMPs) are used to encode trajectories of the desired kinematic state of each robot joint, or, alternatively, each coordinate in the task space~\cite{Schaal2003}.

\subsection{Original DMP Formulation}

To encode a given trajectory, a linear second-order dynamical system with output state $y$ is used, augmented by a forcing term in the acceleration part of the equation. This results in the modified second order system:
\begin{align} \label{transformation_system}
    \tau \dot{z} &= \alpha_z (\beta_z(g-y)-z) + f\\
    \tau \dot y &= z
\end{align}
where $\alpha_z$ and $\beta_z$ are the system's parameters, $\tau>0$ is a temporal scaling factor, $f$ is the forcing term and $g$ is a known goal state acting as the system's attractor~\cite{Schaal2006}. Typically, a critically damped system is selected, using  $\alpha_z = 4\beta_z >0$, with the goal state acting as a global attractor when $f=0$. Due to the used formulation, boundedness of state in the presence of bounded forcing term $f$ and convergence to $y=g,z=0$ when $f=0$ can be proven. 
A first order linear system, called the canonical system, is used to encode the timing of the forcing term, given by:
\begin{equation} \label{canonical_system}
    \tau \dot{s} = -\alpha_s s, \quad \alpha_s>0
\end{equation}
with initial value $s(0)=1$. The phase $s$ decays to zero at the end of the trajectory. 
Typically, the forcing term of Eq.~\ref{transformation_system} is defined as a linear combination of $N$ Radial Basis Functions (RBFs) equally spaced in time, given by:
\begin{equation} \label{forcing_term}
    f(s) = \frac{\sum_{i=1}^{N}\omega_i \Psi_i(s)}{\sum_{i=1}^{N} \Psi_i(s)}s
\end{equation}
with the RBF $\Psi_i(s) = \exp(-h_i(s-c_i)^2)$,
where $c_i$ and $h_i$ denote the centers and widths of each RBF, respectively. 
The use of $s$ as a multiplicative term in Eq.~\ref{forcing_term} acts as a gating function, disabling the forcing term after the canonical system has ended its execution.
Learning of the corresponding weights can be done using different optimization methods.

Encoding of orientation using DMP takes into account the internal geometry of the $\mathcal{S}^3$ space of the quaternions. To encode orientation, we utilize the Quaternion DMP that was introduced in~\cite{Ude2014}, where the geometry of the quaternion space is incorporated in the transformation system.

\subsection{Phase Stopping and Goal Switching}
The canonical system and the phase variable $s$ enable control of the movement's execution timing. 
For example, phase stopping mechanisms can be incorporated to slow down or even stop the execution when the robot is unable to follow the desired trajectory provided by the DMP.
The phase stopping mechanism can be implemented as a modulation of the temporal scaling constant $\tau$, given by:
\begin{equation} \label{temporal_phase_stopping}
    \tau = \tau_a(1+a_\mathrm{ps} \boldsymbol{\epsilon}^{\top}\!\boldsymbol{\epsilon})
\end{equation}
where $\boldsymbol{\epsilon}$ is the filtered error, $a_\mathrm{ps}$ is a positive constant and $\tau_a$ is the original temporal scaling parameter~\cite{Karlsson2018}.

The DMP formulation also enables an elegant way of switching the movement goal online. 
A first order system is introduced to change the goals $g,\boldsymbol{g}_q$ smoothly to the new ones $g_\mathrm{new},\boldsymbol{g}_{q,\mathrm{new}}$. For the classical and orientation DMPs, these systems are defined respectively as:
\begin{align} \label{goal_switching}
    \tau \dot{g} &= \alpha_g(g_\mathrm{new}-g)\\
    \tau \dot{\boldsymbol{g}}_q &= \alpha_{qg}\mathrm{Log}^q(\boldsymbol{g}_{q,\mathrm{new}}*\Bar{\boldsymbol{g}}_q)*\boldsymbol{g}_q
\end{align}
with $\alpha_g,\alpha_{qg}>0$. The goal switching dynamical system can be employed to smoothly transition between primitives~\cite{Pastor2009}.
\subsection{Cartesian Impedance Control and Passivity}

Robots used in human-robot coexistence or cooperation scenarios need to incorporate compliance~\cite{surveyVIC}. 
To achieve this, impedance/admittance control methods are used.
These methods use the robot's operational space dynamics:
\begin{equation} \label{cartesian_dynamics}
    \boldsymbol{M}_x(\boldsymbol{x})\Ddot{\boldsymbol{x}} + \boldsymbol{\mu}(\boldsymbol{x},\dot{\boldsymbol{x}})\dot{\boldsymbol{x}} + \boldsymbol{g}_c(\boldsymbol{x}) = \boldsymbol{W}_u+\boldsymbol{W}_\mathrm{ext}
\end{equation}
where $\boldsymbol{M}_x(\boldsymbol{x})$ is the Cartesian inertia matrix, $\boldsymbol{\mu}(\boldsymbol{x},\dot{\boldsymbol{x}})\dot{\boldsymbol{x}}$ are the Coriolis and centrifugal forces and $\boldsymbol{g}_c(\boldsymbol{x})$, $\boldsymbol{W}_{u}$ and $\boldsymbol{W}_\mathrm{ext}$ are the end-effector gravitational, control and external wrenches, respectively.

Using the non-inertia shaping impedance control law presented in~\cite{OttImpedanceControl}, the closed-loop error dynamics, passive with respect to the external forces, are given by:
\begin{equation} \label{error_dynamics}
\boldsymbol{M}_x(\boldsymbol{x})\Ddot{\Tilde{\boldsymbol{x}}} + \big(\boldsymbol{D}+\boldsymbol{\mu}(\boldsymbol{x},\dot{\boldsymbol{x}})\big)\dot{\Tilde{\boldsymbol{x}}} + \boldsymbol{K} \boldsymbol{e}_{c} =  \boldsymbol{W}_\mathrm{ext}
\end{equation}
where $\boldsymbol{D}$ denotes the positive definite damping matrix, $\boldsymbol{K}$ denotes the stiffness matrix and $\Ddot{\Tilde{\boldsymbol{x}}} = \Ddot{\boldsymbol{x}} - \Ddot{\boldsymbol{x}}_\mathrm{ctr}$, $\dot{\Tilde{\boldsymbol{x}}} = \dot{\boldsymbol{x}} - \dot{\boldsymbol{x}}_\mathrm{ctr}$, $\boldsymbol{e}_{c} = \boldsymbol{x} - \boldsymbol{x}_\mathrm{ctr}$ are the acceleration, velocity and pose errors between the true and the control states.

\section{Methodology}

Our method combines variable impedance control and DMP motion planning, using the robot positions as the planner's feedback, while extracting the DMP's knowledge from human demonstrations. Smooth collaboration is enhanced by the use of phase stopping and goal switching, acting as enabling components. To allow cross-platform application of the generated library, we choose a Force/Torque (F/T)-free reproduction procedure. An overview of the proposed control pipeline is shown in Fig.~\ref{fig:block_diagram}.

\subsection{Stiffness Profile Creation}
\label{sec:4_A}
To create the desired stiffness profile, we utilize the demonstrated F/T profile to obtain a stiffness proportional to the exerted force.
This approach can be considered biologically inspired, similar to the EMG-based approach proposed in~\cite{Yu2022}.
Given a minimum and maximum stiffness $K_\mathrm{min}$ and $K_\mathrm{max}$, and a function $g(W;\theta)$, increasing with respect to $W$, with range $[0,1]$ and design parameters $\theta$, the stiffness of a demonstration for each pose component is:
\begin{equation} \label{Stiffness_Force_Mapping}
    K(W) = (K_\mathrm{max}-K_\mathrm{min}) \cdot g(W;\theta)+K_\mathrm{min}
\end{equation}
The function $g$ is used as a general solution of the presented approach. We use $\theta=[W_\mathrm{min}, W_\mathrm{max}]$ and define $g$ as:
\begin{equation} \label{g_function}
    g(W;\theta) = \left \{\begin{array}{ll}
    0     &  |W| < W_\mathrm{min}\\
    \frac{|W|-W_\mathrm{min}}{W_\mathrm{max}-W_\mathrm{min}}     &  W_\mathrm{min} \leq |W| \leq W_\mathrm{max}\\
    1     &  |W| > W_\mathrm{max}
    \end{array} \right.
\end{equation}
For the rotational stiffness, we create a unified profile $k_o$ for all three axes, derived from the maximum torque demonstrated across them.
Hence, the total stiffness matrix is:
\begin{equation}\label{stiffness_matrix_format}
    \boldsymbol{K} = \begin{bmatrix}
        \boldsymbol{K}_p & 0_3\\ 0_3 & k_o I_3
    \end{bmatrix}
\end{equation}
with $\boldsymbol{K}_p = \mathrm{diag}(k_x,k_y,k_z)$ the translational stiffness, where $\mathrm{diag}(\cdot)$ places its vector argument on the main diagonal. 
The proposed way of encoding results in decoupled stiffness between DoFs, allowing both compliant and stiff behavior of the robot in different segments and directions of the task.

\subsection{Stiffness-Aware Primitive Learning}

The primitive learning procedure consists of two learning stages, requiring a demonstration of Cartesian positions, orientations and end-effector wrenches. 
Each demonstration consists of a sequence of Cartesian poses $\boldsymbol{x}=[\boldsymbol{p},\boldsymbol{q}]$ where $\boldsymbol{p}\in \mathbb{R}^3$ and $\boldsymbol{q}\in \mathcal{S}^3$ denote the end-effector's position and orientation, respectively, and wrenches $\boldsymbol{W}\in\mathbb{R}^6$ exerted at the robot end-effector. 
In the first stage, the end-effector reference trajectory is encoded into DMPs, while a corresponding stiffness profile is obtained through the proposed stiffness estimation method (Section~\ref{sec:4_A}). The resulting stiffness profile is similarly encoded as a DMP.

The second stage of primitive learning is an attempt to accurately represent the force profile of the demonstration. To achieve this, an offset term is learned based on the closed loop of the robot. Assuming perfect tracking of the robot ($\Ddot{\Tilde{\boldsymbol{x}}}=\dot{\Tilde{\boldsymbol{x}}}=\boldsymbol{e} = 0$) in Eq.~\ref{error_dynamics}, the applied force can be seen as an offset term $\boldsymbol{Q}_{\Delta}$ such that:
\begin{equation} \label{CL_Offset}
    \boldsymbol{M}_x(\boldsymbol{x}) \Ddot{\boldsymbol{Q}}_{\Delta} + \big(\boldsymbol{D}+\boldsymbol{\mu}(\boldsymbol{x},\dot{\boldsymbol{x}})\big) \dot{\boldsymbol{Q}}_{\Delta} + \boldsymbol{K} \boldsymbol{Q}_{\Delta} = -\boldsymbol{W}_{r}
\end{equation}
This offset allows the impedance controller to obtain accurate tracking when the force error $\Tilde{\boldsymbol{W}}$ is zero. An RBF representation with respect to the phase variable $s$ is chosen to encode the offset term, given by:
\begin{equation}
    \boldsymbol{Q}_{\Delta}(s) = \begin{cases}
    \dfrac{\sum_{i=1}^{N}\boldsymbol{\phi}_i(s)\boldsymbol{\omega}_i}{\sum_{i=1}^{N}\boldsymbol{\phi}_i(s)}\,s & \text{for } s \geq s_\epsilon, \\[1.2ex]
    \boldsymbol{Q}_{\Delta}(s_\epsilon) & \text{for } s < s_\epsilon.
    \end{cases}
\end{equation}
The choice of an RBF network with phase threshold $s_\epsilon$ is made in order to maintain the final force applied after the primitive execution is finished, similar to~\cite{CMP2016}.
Stacking the measured force and calculated stiffness at each time step and using the vector form of the above RBF $\boldsymbol{Q}_{\Delta}(s) = \boldsymbol{\Phi}(s)\!^{\top} \boldsymbol{\omega}$, we can rewrite Eq.~\ref{CL_Offset} in affine weight form:
\begin{equation} \label{AffineOffset}
    \big( \boldsymbol{M}_x(\boldsymbol{x}) \Ddot{\boldsymbol{\Phi}}(s)\!^{\top} \!+\big(\boldsymbol{D}+\boldsymbol{\mu}(\boldsymbol{x},\dot{\boldsymbol{x}})\big) \dot{\boldsymbol{\Phi}}(s)\!^{\top} \!+ \boldsymbol{K} \boldsymbol{\Phi}(s)\!^{\top} \big) \boldsymbol{\omega} = -\boldsymbol{W}_{r}
\end{equation}
The optimal weights can be found using regression methods, such as Least Squares and Locally Weighted Regression. We simplify the above method by assuming a quasi-static condition ($\Ddot{\boldsymbol{\Phi}}(s)\!^{\top} \! \approx \dot{\boldsymbol{\Phi}}(s)\!^{\top} \! \approx 0$), resulting in:
\begin{equation}
     \boldsymbol{\Phi}(s)\!^{\top} \boldsymbol{\omega} = -\boldsymbol{K}^{-1 }\boldsymbol{W}_{r}
\end{equation}
The quasi-static assumption is not restrictive for our method and is selected for computational efficiency.
Defining the reference force $\boldsymbol{W}_\mathrm{ref} = \boldsymbol{K}\boldsymbol{Q}_{\Delta}$ and the tracking error $\boldsymbol{e} =\boldsymbol{e}_c -\boldsymbol{Q}_{\Delta}$, we obtain from Eq.~\ref{error_dynamics} the force tracking error $\Tilde{\boldsymbol{W}}$:
\begin{equation} \label{closed_loop_force_error}
    \Tilde{\boldsymbol{W}} = \boldsymbol{W}_\mathrm{ext} + \boldsymbol{W}_\mathrm{ref} =\boldsymbol{M}_x(\boldsymbol{x})\Ddot{\Tilde{\boldsymbol{x}}} + \big(\boldsymbol{D}+\boldsymbol{\mu}(\boldsymbol{x},\dot{\boldsymbol{x}})\big)\dot{\Tilde{\boldsymbol{x}}} + \boldsymbol{K}\boldsymbol{e}  
\end{equation}
The forces neglected by the quasi-static assumption are treated as part of the external wrench $\boldsymbol{W}_\mathrm{ext}$.
The learned DMP determines the position and the stiffness during interaction with the environment and the human collaborators.

\subsection{Task-based Generalization}

Although generalization can be obtained by changing the DMP's goal, online modification terms offer an alternative that exploits the dynamical system's robustness to perturbations. To this end, we adapt the coupling from~\cite{Kramberger2018}, obtaining the modified  position, orientation and stiffness DMPs:

\vspace{-.4cm}
\begin{align}
&
\left\{
\begin{aligned}
    \tau \dot{\boldsymbol{z}} &= \alpha_z(\beta_z(\boldsymbol{g}_p+\boldsymbol{c}_p-\boldsymbol{p}_\mathrm{dmp})-\boldsymbol{z})+\boldsymbol{f}_p(s) \\
    \tau \dot{\boldsymbol{p}}_\mathrm{dmp} &= \boldsymbol{z}+\tau\dot{\boldsymbol{c}}_p
\end{aligned}
\right. \raisetag{3.0ex} \label{dmp_used_1} \\[-0.0ex]
&
\left\{
\begin{aligned}
    \tau \dot{\boldsymbol{\eta}} &= \alpha_z\big(\beta_z(2\,\mathrm{Log}^{q}(\boldsymbol{g}_o*\bar{\boldsymbol{q}}_\mathrm{dmp})+\boldsymbol{c}_o)-\boldsymbol{\eta}\big)+\boldsymbol{f}_q(s) \\
    \tau \dot{\boldsymbol{q}}_\mathrm{dmp} &= \tfrac{1}{2}(\boldsymbol{\eta}+\tau\dot{\boldsymbol{c}}_o)*\boldsymbol{q}_\mathrm{dmp}
\end{aligned}
\right. \raisetag{3.0ex} \label{dmp_used_2} \\[-0.0ex]
&
\left\{
\begin{aligned}
    \tau \dot{\boldsymbol{h}} &= \alpha_z(\beta_z(\boldsymbol{g}_K+\boldsymbol{c}_K-\boldsymbol{k}_\mathrm{dmp})-\boldsymbol{h})+\boldsymbol{f}_K(s) \\
    \tau \dot{\boldsymbol{k}}_\mathrm{dmp} &= \boldsymbol{h} + \tau\dot{\boldsymbol{c}}_K + \boldsymbol{c}_{L}
\end{aligned}
\right. \raisetag{3.0ex} \label{dmp_used_3}
\end{align}
with $\boldsymbol{p}_\mathrm{dmp}$, $\boldsymbol{q}_\mathrm{dmp}$ and $\boldsymbol{x}_\mathrm{dmp} = [\boldsymbol{p}_\mathrm{dmp}^{\top}, \boldsymbol{q}_\mathrm{dmp}^{\top}]^{\top}$ denoting the Cartesian position, orientation and total DMP pose, respectively, $\boldsymbol{k}_\mathrm{dmp}=[k_x,k_y,k_z,k_o,k_o,k_o]^{\top}$ contains the diagonal elements of a stiffness matrix in the form of Eq.~\ref{stiffness_matrix_format}, and $\boldsymbol{z}$, $\boldsymbol{\eta}$ and $\boldsymbol{h}$ represent the velocities in normalized time. 
Then, the tracking error $\boldsymbol{e}$ simplifies to $\boldsymbol{e}=\boldsymbol{x}-\boldsymbol{x}_\mathrm{dmp}$, while $\boldsymbol{x}_\mathrm{ctr} = \boldsymbol{x}_\mathrm{dmp}+\boldsymbol{Q}_{\Delta}$.
The coupling term from~\cite{Kramberger2018} is employed to generalize the DMP's goal based on the online perturbations.
In our work, we assume these coupling terms originate from an Artificial Potential Field (APF), resulting in an online modulation of the DMP based on a given criterion. APFs can be seen as cost functions, driving the DMP's variable towards the direction that minimizes the cost.

Generalization of the DMP can address both force adaptation and pose.
To handle the different objectives -- force vs. pose generalization -- we use the offset $\boldsymbol{Q}_{\Delta}(s)$ to classify the objective along each pose component. This classification is dynamic and can change during task execution. We assume that when no force is required, the position error arises from an external disturbance -- e.g., a human indicating the intention to guide the robot to a new position -- whereas when force is needed, the position error is task-induced and requires force adaptation. Through this decomposition into force-related and non-force-related pose components, different potential fields can be employed for each subspace.

To design different objective potentials, a projection matrix $\boldsymbol{P}$ is defined using the learned offset $\boldsymbol{Q}_\mathrm{\Delta}(s)$ as:
\begin{equation} \label{projection_matrix}
    \boldsymbol{P} = \mathrm{diag}\!\big(h\!\left( \boldsymbol{Q}_\mathrm{\Delta}(s)\right)\big)
\end{equation}
with $h(\cdot)=\tanh(|\cdot|)$ acting as a smooth gating function. 
Matrices $\boldsymbol{P}$ and $\boldsymbol{I}_6 - \boldsymbol{P}$ are employed to project a vector onto the force-related and non-force-related directions, respectively.
The use of projection matrices is similar to hybrid force-position control, while allowing for online adaptation of the force-controlled directions.
Hence, the three coupling terms of the DMP are given by:
\begin{align}
    \begin{bmatrix}
      \dot{\boldsymbol{c}}_p\\
         \dot{\boldsymbol{c}}_o
    \end{bmatrix} &=-(\boldsymbol{I}_6-\boldsymbol{P}) \begin{bmatrix}
      \boldsymbol{\Gamma}_p & 0_3\\
         0_3 & \boldsymbol{\Gamma}_o
    \end{bmatrix} \begin{bmatrix}
      \nabla\boldsymbol{ V}_p\\
          \nabla\boldsymbol{ V}_o
    \end{bmatrix}\\
    \dot{\boldsymbol{c}}_K &= -\boldsymbol{P}\boldsymbol{\Gamma}_K \nabla\boldsymbol{ V}_K
\end{align}
with $\boldsymbol{\Gamma}_p$, $\boldsymbol{\Gamma}_o$ and $\boldsymbol{\Gamma}_K$ denoting Symmetric Positive Definite (SPD) matrices, and $V_p$, $V_o$ and $V_K$ representing the cost functions for position, orientation and stiffness, respectively.

An important limitation of encoding stiffness or control gains with trajectory representation methods lies in the geometric constraints of SPD matrices and the bandwidth limitation. To address this, a limit avoidance coupling term must be employed at the velocity level to enable temporal modification. The limits are defined by the maximum desired stiffness $K_\mathrm{max}$ and zero. Each component of the coupling term $\boldsymbol{c}_L$ is thus computed as:
\begin{equation}
   c_{L,i}= -\frac{\gamma_1}{(K_\mathrm{max}-k_i)^3}+\frac{\gamma_2}{k^3_i}
\end{equation}
where $i$ denotes each of $\boldsymbol{k}$'s components, and $\gamma_1,\gamma_2>0$.
The DMP framework allows the integration of more coupling terms to accomplish obstacle avoidance, interaction with the environment, and movement generalization in dynamic environments. Moreover, alternative artificial potentials can be used to drive the position, orientation and stiffness DMP states in the direction that minimizes different task costs.

\subsubsection{Stiffness generalization in co-manipulation}

In the co-manipulation task case, the deviation of the current robot's position from the reference one may imply the force error when force measurement is not available. We propose the use of the online modification potential:
\begin{equation}
    V_K = \frac{1}{2}\|\Tilde{\boldsymbol{W}}\|^2=\frac{1}{2}\|\boldsymbol{W}_\mathrm{ext} + \boldsymbol{K}\boldsymbol{Q}_\mathrm{\Delta}(s)\|^2
\end{equation}
with the partial derivative of the force-related potential being:
\begin{equation}
    \frac{\partial V_K}{\partial K}  = \big( \boldsymbol{W}_\mathrm{ext} +\boldsymbol{K Q}_\mathrm{\Delta}(s) \big) \boldsymbol{Q}_\mathrm{\Delta}(s) 
\end{equation}
Using the closed-loop impedance model (Eq.~\ref{closed_loop_force_error}), neglecting the velocity and acceleration terms under a quasi-static assumption, the force error can be approximated by $\Tilde{\boldsymbol{W}} \approx \boldsymbol{Ke}$, using the pose error in place of the force error. Considering the positive sign of the stiffness $\boldsymbol{K}$ and that the sign of $\boldsymbol{Q}_\mathrm{\Delta}(s)$ is already taken into account due to the matrix $\boldsymbol{P}$, the above simplification results in the coupling term:
\begin{equation}
    \dot{\boldsymbol{c}}_K = - \boldsymbol{P \Gamma}_K \boldsymbol{e}
\end{equation}
This coupling term is a task-specific force generalization term, allowing the robot to become stiffer or more compliant when needed, depending on the task requirements. It also enables the force generalization without using an F/T sensor's feedback, while the adapted goal allows the robot to maintain the desired force when the phase variable converges, enabling more predictable behavior. 
For the orientation case, the direction with the largest torque requirement is used, since stability and passivity can be proven when the orientation stiffness in all three directions is the same.

\subsubsection{Pose generalization in co-manipulation}

Position-based generalization is done similarly, using the position error as a force error indicator. In the non-force-related directions, the desired behavior is similar to an admittance controller, following the externally exerted force of the human collaborator. To this end, we propose the use of the online modification potential:
\begin{equation}
    V_p  = \frac{1}{2}\|\boldsymbol{p}-\boldsymbol{p}_\mathrm{dmp}\|^2
\end{equation}

From the partial derivative of the position-related potential $ \nabla V_p = -(\boldsymbol{p}-\boldsymbol{p}_\mathrm{dmp})$, the corresponding coupling term is:
\begin{equation} \label{position_coupling}
    \dot{\boldsymbol{c}}_p = (\boldsymbol{I}_3-\boldsymbol{P}_{1:3,1:3})\boldsymbol{\Gamma}_p (\boldsymbol{p}-\boldsymbol{p}_\mathrm{dmp})
\end{equation}
where $\boldsymbol{P}_{1:3,1:3}$ denotes the translational block of $\boldsymbol{P}$.
The position-related coupling term inverts the conventional control objective, driving the desired state towards the robot's actual state rather than the reverse. This coupling term is used in the literature to achieve better tracking accuracy of the desired trajectory~\cite{Ijspeert2010}. However, we utilize it to allow the online modification by external forces, achieving position generalization during a collaborative task.

Similarly, to achieve generalization in the robot's orientation, we use the quaternion distance metric as the cost function, resulting in the coupling term:
\begin{equation} \label{orientation_coupling}
    \dot{\boldsymbol{c}}_o = (\boldsymbol{I}_3-\boldsymbol{P}_{4:6,4:6})\boldsymbol{\Gamma}_o \, 2\,\mathrm{Log}^{q}\!\left(\boldsymbol{q}_\mathrm{dmp} \ast \bar{\boldsymbol{q}}\right)
\end{equation}
where $\boldsymbol{P}_{4:6,4:6}$ denotes the rotational block of $\boldsymbol{P}$.

On the real system, unmodeled manipulator dynamics and constant errors from mechanical limitations prevent the coupling term from achieving the intended generalization; filtering the error $\boldsymbol{e}$ addresses this.

\subsection{Enforcing Passivity via Energy Tank}

The stiffness variation and adaptation along with the learned offset $\boldsymbol{Q}_{\Delta}(s)$ allow the robot to interact with the external environment. However, the online adaptation terms together with the variation of stiffness may violate the passivity of the system. To this end, we propose the integration of an energy tank to ensure the passivity of the closed-loop system. 
To exclude the DMP's dynamical systems and the admittance-like coupling terms from the passivity proof, a projection operator is integrated into the coupling term $\boldsymbol{c}_p$, ensuring the boundedness of the planned trajectory.

To study the system's passivity, we define the storage function:
\begin{equation} \label{Storage_function_V_1}
\begin{aligned}
    L_1 = {} & \tfrac{1}{2}\dot{\tilde{\boldsymbol{x}}}\!^{\top}\! \boldsymbol{M}_{\boldsymbol{x}}(\boldsymbol{x}) \dot{\tilde{\boldsymbol{x}}}
    + \tfrac{1}{2}(\boldsymbol{p}-\boldsymbol{p}_\mathrm{dmp})\!^{\top} \boldsymbol{K}_p(\boldsymbol{p}-\boldsymbol{p}_\mathrm{dmp}) \\
    & + k_o(\tilde{v}-1)^2 + k_o\tilde{\boldsymbol{u}}\!^{\top}\!\tilde{\boldsymbol{u}}
\end{aligned}
\end{equation}
with $\Tilde{v}$, $\Tilde{u}$ being the scalar and vector parts of the quaternion difference $q*\Bar{q}_\mathrm{dmp}$. The corresponding derivative is:
\begin{equation}
    \dot{L}_1 = \dot{\Tilde{\boldsymbol{x}}}\!^{\top} \Tilde{\boldsymbol{W}} - \dot{\Tilde{\boldsymbol{x}}}\!^{\top}\!\boldsymbol{D}\dot{\Tilde{\boldsymbol{x}}}+ E
\end{equation}
with $E$ a function obtained from the stiffness variation:
\begin{equation} \label{variable_impedance_function}
    \begin{aligned}
    E = {} & \frac{1}{2}(\boldsymbol{p}-\boldsymbol{p}_\mathrm{dmp})\!^{\top}
    \dot{\boldsymbol{K}}_p(\boldsymbol{p}-\boldsymbol{p}_\mathrm{dmp})\\
    & +\dot{k}_o((\Tilde{v}-1)^2+\Tilde{\boldsymbol{u}}\!^{\top}\!\Tilde{\boldsymbol{u}})
    \end{aligned}
\end{equation}
The passivity of the system can be proved if $E\leq 0$, which holds for $\dot{\boldsymbol{K}}_p,\dot{k}_o \leq 0$:
\begin{equation} \label{passivity_negative_impedance_derivative}
    \dot{L}_1 \, \leq \, \dot{\Tilde{\boldsymbol{x}}}\!^{\top}  \Tilde{\boldsymbol{W}} - \dot{\Tilde{\boldsymbol{x}}}\!^{\top}\!\boldsymbol{D}\dot{\Tilde{\boldsymbol{x}}} \, \leq \, \dot{\Tilde{\boldsymbol{x}}}\!^{\top} \Tilde{\boldsymbol{W}}
\end{equation}
Based on Eq.~\ref{passivity_negative_impedance_derivative}, the system with input the force difference $\Tilde{\boldsymbol{W}}$ and output $\dot{\Tilde{\boldsymbol{x}}}$ is strictly output passive~\cite{Khalil}.

However, a positive value of $E$ originating from positive values of the diagonal matrix $\dot{\boldsymbol{K}}_p$ or the scalar rotational stiffness derivative $\dot{k}_o$ may result in a violation of the system's passivity. Energy tanks allow actions that violate passivity up to a certain extent, ensuring passivity even when the system appears as non-passive in the short run. Energy tanks store the dissipated energy by the damping term of the closed loop or the negative stiffness derivative, so that it can be used when the robot needs to stiffen up its controller and follow the desired position and force profile.

In the classic energy tank implementations as presented in~\cite{Ferraguti2013}, stiffness is split into a constant and a varying part, setting the time-varying part to zero when the tank is empty. 
In this work, due to the DMP encoding of stiffness, a less conservative alternative is proposed, multiplying the stiffness derivative with a gating function, ensuring smooth stiffness without sudden decreases when the energy tank is depleted.

To define the energy tank dynamics, we reformulate Eq.~\ref{variable_impedance_function} using the DMP dynamics defined in Eq.~\ref{dmp_used_3} as follows:
\begin{equation}
    \begin{aligned}
    E = {} & \frac{1}{2}(\boldsymbol{p}-\boldsymbol{p}_\mathrm{dmp})\!^{\top}\hat{\boldsymbol{K}}_p(\boldsymbol{p}-\boldsymbol{p}_\mathrm{dmp})\\
    & +\hat{k}_o((\Tilde{v}-1)^2+\Tilde{\boldsymbol{u}}\!^{\top}\!\Tilde{\boldsymbol{u}})
    \end{aligned}
\end{equation}
where $\hat{\boldsymbol{K}}_p = \mathrm{diag} \big( [ \boldsymbol{I}_3 \,\, \boldsymbol{0}_3 ] (\boldsymbol{h} + \tau\dot{\boldsymbol{c}}_K + \boldsymbol{c}_{L})/\tau \big)$ and $\hat{k}_o = [\boldsymbol{0}_{1 \times 5} \,\, 1] (\boldsymbol{h} + \tau\dot{\boldsymbol{c}}_K + \boldsymbol{c}_{L})/\tau$.
To implement the energy tank, a tank state $T$ with two-term dynamics is added to the system:
\begin{equation} \label{Energy_Tank_Dynamics}
\dot{T} = \frac{f_1(T)}{2}\dot{\tilde{\boldsymbol{x}}}^{\top}\!\boldsymbol{D}\dot{\tilde{\boldsymbol{x}}} - \frac{f_2(T,E)}{2}E
\end{equation}
The first term of Eq.~\ref{Energy_Tank_Dynamics} is a positive definite term multiplied by the gating function $f_1(T)$. This term is used to redirect the energy lost to damping into the energy tank, recharging the energy tank when possible. The function $f_1(T)$ simply stops the tank recharge when the tank is at its maximum value $\Bar{T}$; therefore:
\begin{equation} \label{f_1_condition}
    f_1(T) = \begin{cases}
    0 & \text{if } T \geq \bar{T}, \\
    \geq 0 & \text{otherwise.}
    \end{cases}
\end{equation}

The second term is the passivity-violating term multiplied by $f_2(T,E)$. When this term is negative -- i.e., passivity is not violated -- energy is added to the tank; when it is positive, energy is drained. The energy reduction allows non-passive behaviors, such as a positive stiffness derivative. The gating function $f_2(T,E)$ regulates these actions: it halts the recharging once the tank reaches its upper bound $T\geq \Bar{T}$, and prevents the tank energy from dropping below $0$. Accordingly, $f_2(T,E)$ should satisfy the following condition:
\begin{equation} \label{f_2_condition}
    f_2(T,E) = \begin{cases}
    0 & \text{if } T \geq \bar{T} \text{ and } E \leq 0, \\
    0 & \text{if } T \leq 0 \text{ and } E \geq 0, \\
    \geq 0 & \text{otherwise.}
    \end{cases}
\end{equation}
Overall, functions $f_1$ and $f_2$ ensure that the energy tank variable $T$ remains within $[0,\Bar{T}]$ during both tank recharging and dissipation phases.
The integration of the energy tank requires the modification of the standard stiffness DMP described in Eq.~\ref{dmp_used_3}, as follows:
\begin{align}
\left\{
\begin{aligned}
    \tau \dot{\boldsymbol{h}} &= \alpha_z(\beta_z(\boldsymbol{g}_K+\boldsymbol{c}_K-\boldsymbol{k})-\boldsymbol{h})+\boldsymbol{f}_K(s) \\
    \tau \dot{\boldsymbol{k}} &= f_3(T,E) (\boldsymbol{h}+\tau \dot{\boldsymbol{c}}_K+\boldsymbol{c}_L)
\end{aligned}
\right. \raisetag{3.0ex} \label{Tank_Stiffness_Derivative}
\end{align}
which defines the controller's stiffness of Eq.~\ref{stiffness_matrix_format} as $\boldsymbol{K}=\mathrm{diag}(\boldsymbol{k})$.
The function $f_3(\cdot)$ acts as a switch for the stiffness derivative based on the energy tank status. To obtain passive behavior, $f_3$ should satisfy the condition:
\begin{equation} \label{Energy_Tank_Stability_Condition}
    \big(f_3(T,E)-f_2(T,E)\big) \cdot E \, \leq \, 0
\end{equation}
The conditions imposed on $f_1$, $f_2$ and $f_3$ (Eqs.~\ref{f_1_condition},~\ref{f_2_condition}~and~\ref{Energy_Tank_Stability_Condition}) can be satisfied by a broad class of functions. In this work, we adopt the smooth step functions proposed in~\cite{Kronander2016Passive}.

Having defined the functions used in the tank dynamics and stiffness derivative, we can complete the passivity proof. To this end, the tank state is incorporated into Eq.~\ref{Storage_function_V_1}, yielding the storage function of the overall system:
\begin{equation} \label{total_storage_function}
    L = L_1 + T
\end{equation}
Considering the derivative of the storage function of Eq.~\ref{total_storage_function} and using the closed-loop expression in Eq.~\ref{closed_loop_force_error} and the skew-symmetry property of $\dot{\boldsymbol{M}}_x(\boldsymbol{x}) -2\boldsymbol{\mu}(\boldsymbol{x},\dot{\boldsymbol{x}})$, we obtain:
\begin{equation}
    \dot{L} = \dot{\tilde{\boldsymbol{x}}}\!^{\top} \tilde{\boldsymbol{W}}
    - \dot{\tilde{\boldsymbol{x}}}\!^{\top}\! \boldsymbol{D} \dot{\tilde{\boldsymbol{x}}}
    + E
    + \dot{T}
\end{equation}
From the energy tank dynamics in Eq.~\ref{Energy_Tank_Dynamics} and the derivative of $K$ in Eq.~\ref{Tank_Stiffness_Derivative}, the derivative of the storage function is:
\begin{equation}
    \dot{L} = \dot{\Tilde{\boldsymbol{x}}}\!^{\top} \Tilde{\boldsymbol{W}} - \Big(1-\frac{f_1(T)}{2}\Big)\dot{\Tilde{\boldsymbol{x}}}\!^{\top}\!\boldsymbol{D}\dot{\Tilde{\boldsymbol{x}}} + \frac{f_3(T,E)-f_2(T,E)}{2}E
\end{equation}
Using the condition in Eq.~\ref{Energy_Tank_Stability_Condition} and $\Big(1-\tfrac{f_1(T)}{2}\Big) \geq 0$:
\begin{equation} \label{passivity_result}
     \dot{L} \leq \dot{\Tilde{\boldsymbol{x}}}\!^{\top} \Tilde{\boldsymbol{W}}
\end{equation}
which proves that $(\dot{\Tilde{\boldsymbol{x}}},\Tilde{\boldsymbol{W}})$ is a passive pair and the system is strictly output passive with input $\Tilde{\boldsymbol{W}}$ and output $\dot{\Tilde{\boldsymbol{x}}}$. 
This outcome extends to asymptotic stability when the force tracking error is zero: for $\Tilde{\boldsymbol{W}}=0$, the storage function acts as a Lyapunov function with a negative semi-definite derivative, ensuring the convergence of the robot state to the desired trajectory.

\begin{figure*}[t]
\centering
\captionsetup[subfloat]{captionskip=0pt}
\subfloat[Exp. 1: reproduction of the first library primitive with $\boldsymbol{Q}_\mathrm{\Delta}(s)=0$ and $\tau=\tau_a$; a position offset appears along $z$ due to unmodeled gravitational forces on the end-effector. \label{fig:exp1}]{\includegraphics[width=0.24\linewidth]{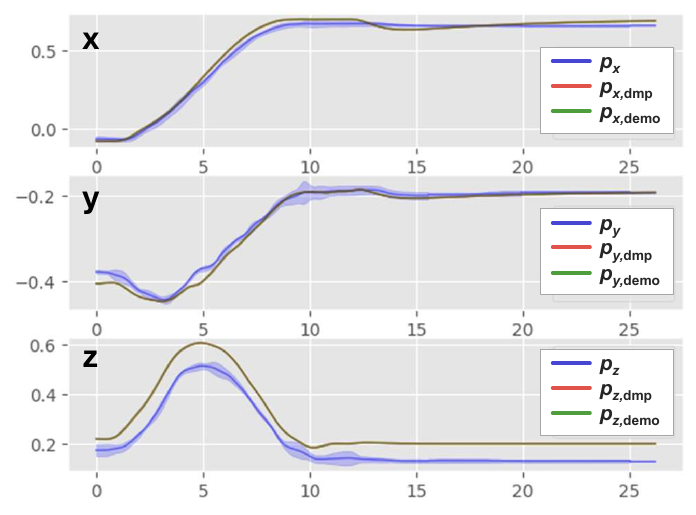}}\hfill
\hspace{2pt}
\subfloat[Exp. 2: generalization of the first library primitive under human guidance, with constant stiffness and $\boldsymbol{Q}_{\Delta}(s) = 0$; the human drives the DMP toward a new goal along $y$ with a small continuous force (right panel), while the position offset along $z$ persists (left panel). \label{fig:exp2}]{%
  \includegraphics[width=0.24\linewidth]{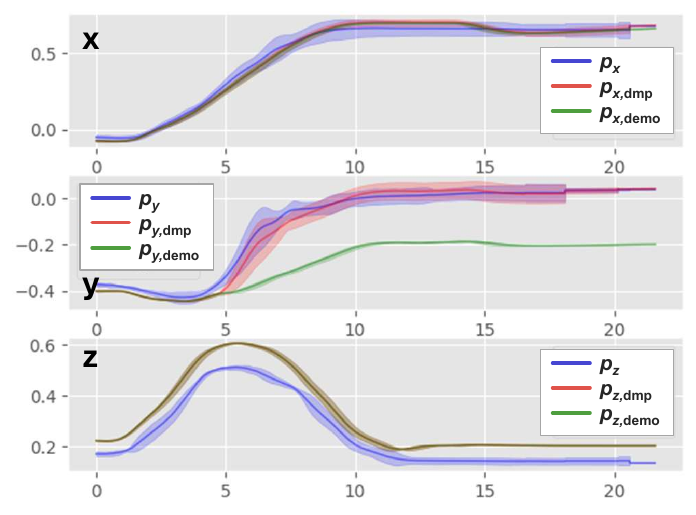}\hspace{0pt}%
  \includegraphics[width=0.24\linewidth]{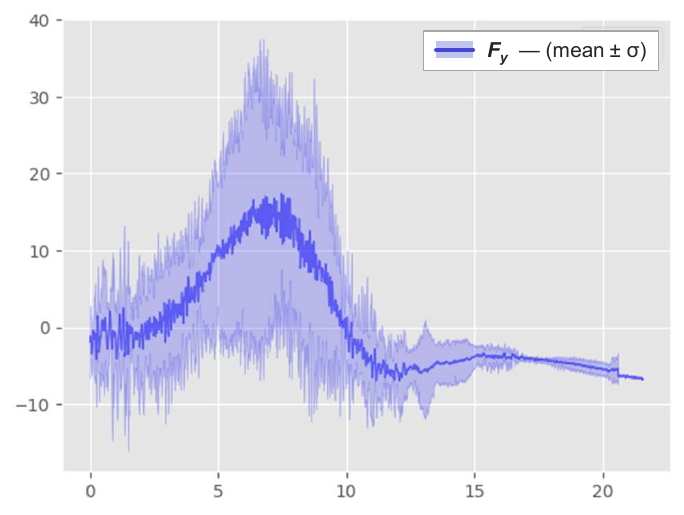}}
\hspace{2pt}
\subfloat[Exp. 3: transition between library primitives under human guidance, with the second DMP bridging two segments of the first; increased position variance marks transitions. \label{fig:exp3}]{\includegraphics[width=0.24\linewidth]{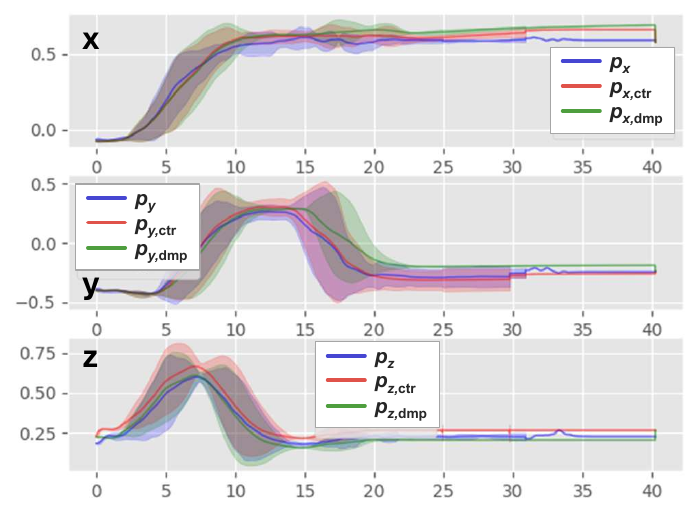}}\\[-0.4ex]

\subfloat[Exp. 4: stiffness generalization during reproduction of the first primitive (robot position, left panel); the generalized $z$-axis stiffness (blue, right panel) deviates from the demonstrated one (red), as the human cannot reproduce the demonstrated motion and timing exactly. \label{fig:exp4}]{%
  \includegraphics[width=0.24\linewidth]{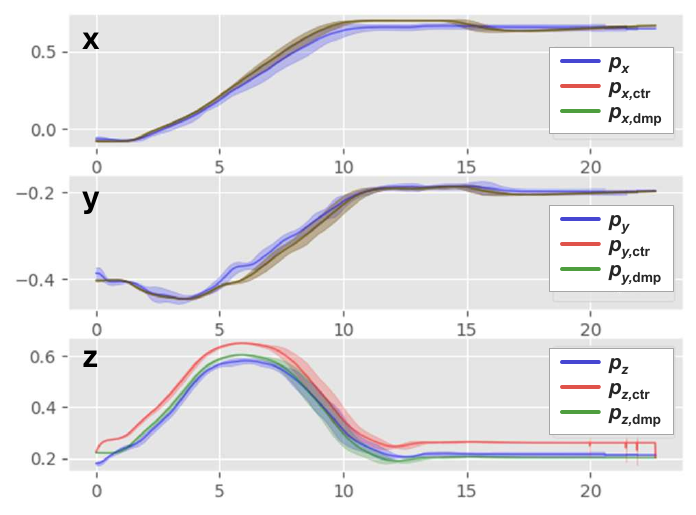}\hspace{0pt}%
  \includegraphics[width=0.24\linewidth]{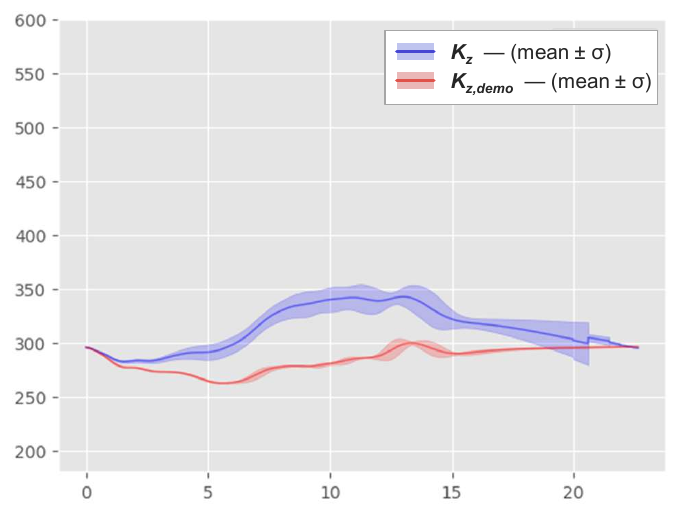}}
\hspace{4pt}
\subfloat[Exp. 5: stiffness generalization under online load change (robot position, left panel); the desired stiffness (blue, right panel) rises above the demonstrated profile, generating the forces required to compensate for the added weight while tracking the demonstrated poses. \label{fig:exp5}]{%
  \includegraphics[width=0.24\linewidth]{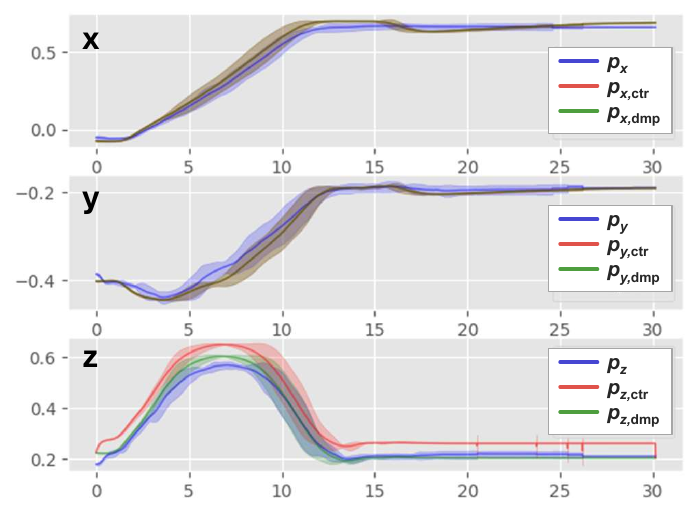}\hspace{0pt}%
  \includegraphics[width=0.24\linewidth]{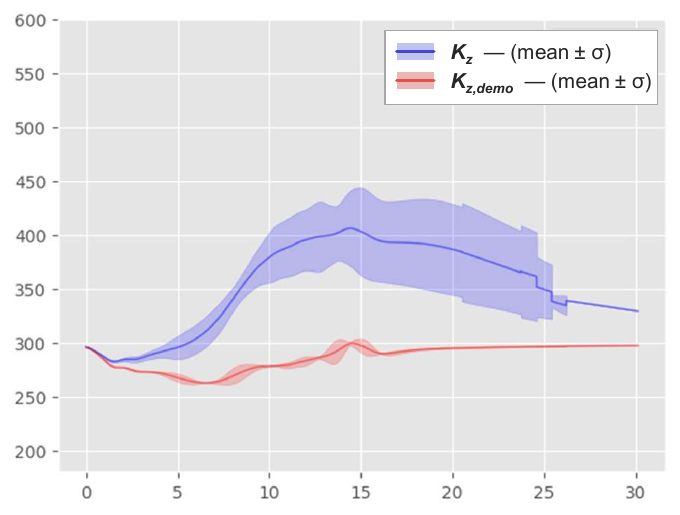}}
\vspace{-.2cm}
\caption{\small{Results across the five experiments, each repeated five times; lines and shaded regions denote mean and standard deviation.}}
\label{fig:grid}
\vspace{-.5cm}
\end{figure*}

\begin{figure}[t]
    \centering
    \includegraphics[width=0.99\linewidth]{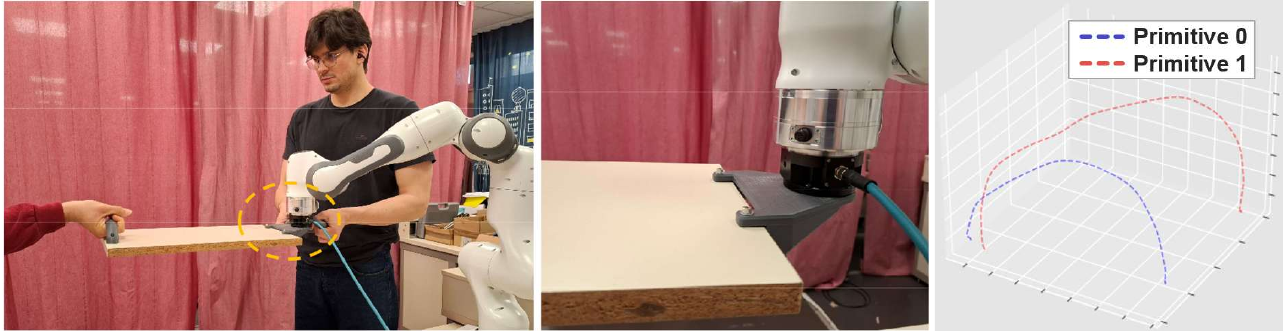}
    \caption{\small{\textbf{Left:} Demonstration procedure for generating a primitive trajectory. A human operator (right) guides the robot in gravity-compensation mode via kinesthetic teaching, while a collaborator (left) manipulates the object through its handle. The dashed line indicates the F/T sensor. \textbf{Middle:} The F/T sensor is mounted between the robot's tip and the object. \textbf{Right:} Two DMPs learned from demonstration trajectories, forming the MP library.}}
    \vspace{-.7cm}
    \label{fig:demo_ft}
\end{figure}

\section{Experimental Evaluation}

We experimentally evaluate the proposed human-robot co-manipulation scheme in a real-life load-carrying scenario. The experimental setup consists of a 7-DoF robotic manipulator (Franka Emika Panda) and a wooden board firmly attached to the robot's tip. A six-axis F/T sensor (SensONE, Bota Systems) is interposed between the two components, measuring the forces and torques exerted on the robot during the demonstration execution, as shown in Fig.~\ref{fig:demo_ft}~(middle). The wooden board serves as the shared object to be co-manipulated by the robot and the human. Both the robot and the F/T sensor are connected to an Ubuntu PC with a real-time kernel and controlled through ROS and C++.

Demonstrations of human collaborative actions are obtained via kinesthetic teaching. One participant holds the object's handle as in the real scenario, while another participant physically moves the robot through a 3D-printed handle. The sensor captures the forces and torques generated by this interaction. Fig.~\ref{fig:demo_ft}~(left) depicts a frame of the demonstration process. The process is performed twice, yielding two trajectories formulated as DMPs, shown in Fig.~\ref{fig:demo_ft}~(right).

We conduct five different experiments, each repeated five times to assess repeatability, reporting the mean and standard deviation of the measurements. Each experiment showcases the necessity of each of the novel components of the framework. Although not validated separately, the proposed force-related task pose decomposition is essential for achieving both pose and stiffness generalization, two distinct problems with different objectives, investigated in Experiments 2, 4 and 5.

In the first experiment, the original DMP's~\cite{Schaal2003} ability to reproduce the library's first primitive is investigated. To disable the modifications introduced by our framework, we set $\boldsymbol{Q}_{\Delta}(s) = 0$ and $\tau = \tau_a$. The human collaborator tries to reproduce the original trajectory by following the robot. As shown in Fig.~\ref{fig:exp1}, the system follows the demonstrated trajectory along $x$ and $y$ but fails along $z$ due to gravitational forces acting on the end-effector, which are not considered during DMP training.

The second experiment evaluates the framework's capacity to generalize the library's first primitive using the adaptive task-based pose generalization method under human guidance. This requires setting a constant stiffness and $\boldsymbol{Q}_{\Delta}(s) = 0$. The human guides the wooden board toward a new target pose that was not included in the DMP training data. As shown in Fig.~\ref{fig:exp2}~(left), the human intention along $y$ differs from the demonstrated one (green). However, as in the first experiment, the robot cannot follow the original trajectory along $z$. A small continuous force drives the DMP to a new goal, as depicted in Fig.~\ref{fig:exp2}~(right).

The framework's ability to transition between the primitives stored in the library under human guidance is examined in the third experiment. During the execution, the human collaborator aims to combine different segments of the learned primitives, using the second primitive as an intermediate step between two segments of the first primitive. This experiment can be interpreted as a misclassification scenario as well, demonstrating the framework's robustness. A nearest-neighbor-based approach is used to identify the intended primitive, utilizing each demonstration's critical points as anchors for each primitive. 
The DMP formulation allows for smooth transitions between identified primitives. The robot's and DMP's positions in Fig.~\ref{fig:exp3} illustrate the transition procedure. 
The onset of the transition is marked by the increased position variance, while its completion is indicated by the sudden drop in variance around $t=7\,\mathrm{s}$.

The remaining experiments investigate the framework's ability to generalize the first primitive's stiffness utilizing the proposed variable stiffness-based force generalization method. Concretely, Experiment 4 evaluates the controller's capacity to adapt its stiffness to compensate for the disturbances induced by the human collaborator during task execution, implicitly providing human guidance.
As illustrated in Fig.~\ref{fig:exp4}~(right), although the objective is primitive reproduction, the stiffness profile generated during generalization (blue) differs from the demonstrated one (red).
This deviation arises from the human's inability to reproduce the exact movement and timing of the demonstration. 
Only the $z$-axis stiffness is reported, as the task only produces forces along this axis, while the other gains are held constant at $200\,\mathrm{N/m}$.
In Experiment 5, the stiffness adaptation is tested under an online load change. As shown in Fig.~\ref{fig:exp5}~(right), the desired stiffness profile (blue) transitions from the lower stiffness found in the demonstration (red) to a higher one, enabling lifting and handling of the load. The increased stiffness is necessary to track the demonstrated poses while creating the desired forces to compensate for the added weight.

\section{Conclusion}

In this paper, we proposed a human-robot collaboration framework, utilizing DMPs and impedance control. We also proposed a task-based generalization procedure, allowing smooth real-time generalization of the position, orientation and stiffness learned by demonstration, generating new positional and force profiles to achieve the desired task. We ensure the safety of our framework through an energy tank that guarantees system passivity. Finally, we experimentally validate the framework's abilities, highlighting the necessity of adaptation during collaboration in force-related tasks.
In future work, we aim to extract the task APFs used for task-specific generalization, using methods such as Inverse Reinforcement Learning. APF learning will allow us to create multi-task primitive libraries, leading to enhanced autonomy in human-robot collaboration.
We also plan to evaluate the framework across additional tasks and with multiple human collaborators.
Moreover, vision-based task recognition and human intention prediction can be integrated into the current framework to enable a more complete and realistic collaboration setup.

\bibliography{IEEEabrv,references.bib}

\begin{thebibliography}{10}
\providecommand{\url}[1]{#1}
\csname url@samestyle\endcsname
\providecommand{\newblock}{\relax}
\providecommand{\bibinfo}[2]{#2}
\providecommand{\BIBentrySTDinterwordspacing}{\spaceskip=0pt\relax}
\providecommand{\BIBentryALTinterwordstretchfactor}{4}
\providecommand{\BIBentryALTinterwordspacing}{\spaceskip=\fontdimen2\font plus
\BIBentryALTinterwordstretchfactor\fontdimen3\font minus
  \fontdimen4\font\relax}
\providecommand{\BIBforeignlanguage}[2]{{%
\expandafter\ifx\csname l@#1\endcsname\relax
\typeout{** WARNING: IEEEtran.bst: No hyphenation pattern has been}%
\typeout{** loaded for the language `#1'. Using the pattern for}%
\typeout{** the default language instead.}%
\else
\language=\csname l@#1\endcsname
\fi
#2}}
\providecommand{\BIBdecl}{\relax}
\BIBdecl

\bibitem{CobotSurvey2019}
S.~El~Zaatari, M.~Marei, W.~Li, and Z.~Usman, ``Cobot programming for
  collaborative industrial tasks: An overview,'' \emph{Robotics and Autonomous
  Systems}, vol. 116, pp. 162--180, Jun. 2019.

\bibitem{Dou2022}
S.~Dou, J.~Xiao, K.~Zhao, H.~Yuan, and H.~Liu, ``A robot skill learning
  framework based on compliant movement primitives,'' \emph{Journal of
  Intelligent \& Robotic Systems}, vol. 104, Mar. 2022.

\bibitem{Zhang2022}
Y.~Zhang, F.~Zhao, and Z.~Liao, ``Learning and generalizing variable impedance
  manipulation skills from human demonstrations,'' in \emph{2022 IEEE/ASME
  International Conference on Advanced Intelligent Mechatronics (AIM)}, 2022,
  pp. 810--815.

\bibitem{Yu2022}
X.~Yu, P.~Liu, W.~He, Y.~Liu, Q.~Chen, and L.~Ding, ``Human-robot variable
  impedance skills transfer learning based on dynamic movement primitives,''
  \emph{IEEE Robotics and Automation Letters}, vol.~7, no.~3, pp. 6463--6470,
  2022.

\bibitem{AbuDakka2015}
F.~Abu-Dakka, B.~Nemec, J.~Jorgensen, T.~Savarimuthu, N.~Krüger, and A.~Ude,
  ``Adaptation of manipulation skills in physical contact with the environment
  to reference force profiles,'' \emph{Autonomous Robots}, vol.~39, May 2015.

\bibitem{Zeng2022}
C.~Zeng, Y.~Li, J.~Guo, Z.~Huang, N.~Wang, and C.~Yang, ``A unified parametric
  representation for robotic compliant skills with adaptation of impedance and
  force,'' \emph{IEEE/ASME Transactions on Mechatronics}, vol.~27, no.~2, pp.
  623--633, 2022.

\bibitem{Gams2014}
A.~Gams, B.~Nemec, A.~J. Ijspeert, and A.~Ude, ``Coupling movement primitives:
  Interaction with the environment and bimanual tasks,'' \emph{IEEE
  Transactions on Robotics}, vol.~30, no.~4, pp. 816--830, 2014.

\bibitem{Kramberger2018}
A.~Kramberger, E.~Shahriari, A.~Gams, B.~Nemec, A.~Ude, and S.~Haddadin,
  ``Passivity based iterative learning of admittance-coupled dynamic movement
  primitives for interaction with changing environments,'' in \emph{2018
  IEEE/RSJ International Conference on Intelligent Robots and Systems (IROS)},
  2018, pp. 6023--6028.

\bibitem{Dong2021}
J.~Dong, W.~Si, and C.~Yang, ``A {DMP}-based online adaptive stiffness
  adjustment method,'' in \emph{IECON 2021 – 47th Annual Conference of the
  IEEE Industrial Electronics Society}, 2021, pp. 1--6.

\bibitem{Kronander2016}
K.~Kronander and A.~Billard, ``Stability considerations for variable impedance
  control,'' \emph{IEEE Transactions on Robotics}, vol.~32, no.~5, pp.
  1298--1305, 2016.

\bibitem{Shahriari2017}
E.~Shahriari, A.~Kramberger, A.~Gams, A.~Ude, and S.~Haddadin, ``Adapting to
  contacts: Energy tanks and task energy for passivity-based dynamic movement
  primitives,'' in \emph{2017 IEEE-RAS 17th International Conference on
  Humanoid Robotics (Humanoids)}, 2017, pp. 136--142.

\bibitem{Lai2022}
Y.~Lai, G.~Paul, Y.~Cui, and T.~Matsubara, ``User intent estimation during
  robot learning using physical human robot interaction primitives,''
  \emph{Autonomous Robots}, vol.~46, Feb. 2022.

\bibitem{Kordia2021}
A.~H. Kordia and F.~S. Melo, ``Movement recognition and prediction using
  {DMPs},'' in \emph{2021 IEEE International Conference on Robotics and
  Automation (ICRA)}, 2021, pp. 8544--8550.

\bibitem{Schaal2003}
S.~Schaal, J.~Peters, J.~Nakanishi, and A.~Ijspeert, ``Learning movement
  primitives,'' in \emph{Robotics Research. The Eleventh International
  Symposium}, P.~Dario and R.~Chatila, Eds.\hskip 1em plus 0.5em minus
  0.4em\relax Berlin, Heidelberg: Springer Berlin Heidelberg, 2005, pp.
  561--572.

\bibitem{Schaal2006}
S.~Schaal, \emph{Dynamic Movement Primitives --- A Framework for Motor Control
  in Humans and Humanoid Robotics}.\hskip 1em plus 0.5em minus 0.4em\relax
  Tokyo: Springer Tokyo, 2006, pp. 261--280.

\bibitem{Ude2014}
A.~Ude, B.~Nemec, T.~Petrić, and J.~Morimoto, ``Orientation in {C}artesian
  space dynamic movement primitives,'' in \emph{2014 IEEE International
  Conference on Robotics and Automation (ICRA)}, 2014, pp. 2997--3004.

\bibitem{Karlsson2018}
M.~Karlsson, A.~Robertsson, and R.~Johansson, ``Convergence of dynamical
  movement primitives with temporal coupling,'' in \emph{2018 European Control
  Conference (ECC)}, 2018, pp. 32--39.

\bibitem{Pastor2009}
P.~Pastor, H.~Hoffmann, T.~Asfour, and S.~Schaal, ``Learning and generalization
  of motor skills by learning from demonstration,'' in \emph{2009 IEEE
  International Conference on Robotics and Automation}, 2009, pp. 763--768.

\bibitem{surveyVIC}
F.~Abu-Dakka and M.~Saveriano, ``Variable impedance control and learning -- a
  review,'' \emph{Frontiers in robotics and {AI}}, vol.~7, Oct. 2020.

\bibitem{OttImpedanceControl}
C.~Ott, \emph{Cartesian Impedance Control of Redundant and Flexible-Joint
  Robots}, 1st~ed.\hskip 1em plus 0.5em minus 0.4em\relax Springer, 2008.

\bibitem{CMP2016}
M.~Deniša, A.~Gams, A.~Ude, and T.~Petrič, ``Learning compliant movement
  primitives through demonstration and statistical generalization,''
  \emph{IEEE/ASME Transactions on Mechatronics}, vol.~21, no.~5, pp.
  2581--2594, 2016.

\bibitem{Ijspeert2010}
A.~J. Ijspeert, J.~Nakanishi, T.~Shibata, and S.~Schaal, ``Nonlinear dynamical
  systems for imitation with humanoid robots,'' in \emph{Proceedings of the
  IEEE/RAS International Conference on Humanoids Robots (Humanoids2001)}, 2001,
  pp. 219--226.

\bibitem{Khalil}
H.~K. Khalil, \emph{Nonlinear Systems}, 3rd~ed.\hskip 1em plus 0.5em minus
  0.4em\relax Upper Saddle River, NJ: Prentice-Hall, 2002.

\bibitem{Ferraguti2013}
F.~Ferraguti, C.~Secchi, and C.~Fantuzzi, ``A tank-based approach to impedance
  control with variable stiffness,'' in \emph{2013 IEEE International
  Conference on Robotics and Automation}, 2013, pp. 4948--4953.

\bibitem{Kronander2016Passive}
K.~Kronander and A.~Billard, ``Passive interaction control with dynamical
  systems,'' \emph{IEEE Robotics and Automation Letters}, vol.~1, no.~1, pp.
  106--113, 2016.

\end{thebibliography}
\bibliographystyle{IEEEtran}

\end{document}